\documentclass[10pt]{article}
\PassOptionsToPackage{numbers,sort&compress}{natbib}
\usepackage[preprint]{tmlr}
\setcitestyle{numbers,square,comma}

\usepackage{hyperref}
\usepackage{url}
\usepackage{graphicx}
\usepackage{amsmath,amssymb,amsfonts}
\usepackage{amsthm}
\usepackage{mathrsfs}
\usepackage{xcolor}
\usepackage{textcomp}
\usepackage{booktabs}
\usepackage{makecell}
\usepackage{siunitx}
\DeclareSIUnit{\pp}{pp}
\usepackage{placeins}
\usepackage{float}

\DeclareSIUnit{\MB}{MB}
\DeclareSIUnit{\GB}{GB}

\hypersetup{hidelinks}

\title{Training-Seed Sensitivity in NeuralBoneReg: A Training-Free Distance-Grid Alternative}

\author{\name Hamed Amini \email hamed.amini73@sharif.edu \\
	\addr Department of Computer Engineering\\
	Sharif University of Technology
	\AND
	\name Shohreh Kasaei \email kasaei@sharif.edu \\
	\addr Department of Computer Engineering\\
	Sharif University of Technology}

\def\month{MM}
\def\year{YYYY}
\def\openreview{\url{https://openreview.net/forum?id=XXXX}}


\begin{document}
	\raggedbottom
	
	\maketitle
	{\renewcommand{\thefootnote}{}\footnotetext{A large language model was used for language editing only.}}
	
	\begin{abstract}
		Matching a preoperative human bone model with incomplete and noisy intraoperative points is an important task in computer-assisted orthopedic surgery. However, the similar shapes of long bones can make registration difficult by creating local minima. Multi-start iterative closest point (ICP) needs no training data but achieves success rates of only 30.3--65.3\%, while supervised methods need paired data that are not easy to obtain. The NeuralBoneReg method learns an unsigned distance field (UDF) for each bone without using paired data. Yet its results may change depending on the training seed. In this study, the effect of training seeds is measured, and the trained UDF is compared with a training-free precomputed point-cloud distance grid (PDG), combined with caching and plateau-based early stopping to reduce runtime. A preoperative point cloud and an arbitrary initial pose (rotations within $\pm180^\circ$, translations within \SI{500}{mm}) are assumed. Six UDF models are trained and PDG is run with 6 optimizer seeds, using 20 perturbations per case. Seventy SpineDepth cases, 15 UltraBonesHip cases, and 28 UltraBones100k cases are evaluated. A run is counted as successful only if the translation error is under \SI{4}{mm} and the rotation error is under $5^\circ$. UDF training runs give different results, with success rate (SR) gaps of 8.9 to 12.4 percentage points (pp). For a fixed UDF, changing the optimizer seed results in a smaller variation of \SIrange{2.0}{5.3}{\pp}. On SpineDepth, the SR increases from 88.8\% to 97.1\% with PDG. On UltraBonesHip, the PDG's SR is \SI{12.9}{\pp} above the average for the 6 UDF models. Caching and early stopping account for most of the speedup, which reaches up to $21\times$ for the full pipeline (UltraBonesHip). On the other hand, building the grid at \SI{2}{mm} takes \SI{297}{s} on average for tibia and fibula, longer than UDF training (about \SI{264}{s}). For UltraBones100k, the 6 UDF models have an average SR of 88.1\%, versus 86.5\% for PDG averaged over 6 optimizer seeds. PDG is tested on only a small set of cases, with no clinical evaluation. The evaluation results also influenced the choice of voxel size and other hyperparameters. Registration errors are still observed in some tibia and fibula cases.
		
	\end{abstract}

	\section{Introduction}\label{sec:intro}
	Matching a preoperative bone model with surface points collected during surgery is important in computer-assisted orthopedic and spinal surgery (CAOS)~\citep{joskowicz2016computers,zheng2015computer}. Points from depth cameras and tracked ultrasound are often incomplete and noisy~\citep{wein2015automatic,salehi2017precise}. The approximate symmetry of long bones can also lead to local minima~\citep{ciganovic2018registration}. Data-driven registration methods often rely on large paired datasets~\citep{huang2021predator,qin2023geotransformer,huang2026castv2}. However, annotated clinical data collected from different sources remain limited~\citep{hohlmann2024ultrasound,unberath2021impact}. NeuralBoneReg~\citep{wu2026neuralbonereg} is a self-supervised method related to test-time training~\citep{sun2020test}. Before surgery, a network is trained for each preoperative bone surface~\citep{wu2026ultraboneudf,ma2020neuralpull,chen2024neural}. The network's predicted unsigned distance field (UDF) values are used during registration. Because the network weights are initialized randomly, training on the same point cloud can produce different fields. The accuracy of these predicted distances is not checked during registration. Previous studies have investigated random-seed effects in implicit neural representations~\citep{alsakabi2026ja}. Whether these effects also influence neural-field-based bone registration has not yet been investigated.
	
	Therefore, a precomputed point-cloud distance grid (PDG) is used, which is obtained directly from the point cloud and requires no network training. Earlier registration methods have used precomputed distance transforms. NeuralBoneReg also presents a distance-volume variant, although its accuracy is lower~\citep{wu2026neuralbonereg}. This variant was not evaluated because its implementation was not available.
	
	The main contributions of this work are summarized as follows:
	\begin{itemize}
		\item The effects of different training and optimizer seeds on registration were studied across 3 datasets.
		\item Three representations were compared: direct UDF, cached UDF, and PDG.
		\item The methods were compared at matched grid spacings to examine the effects of field type, caching, and early stopping separately.
		\item Registration failures were examined, and the time and memory costs for long, thin bones were assessed.
	\end{itemize}

	\section{Proposed Method}\label{sec:methods}

	\begin{figure}[!t]
		\centering
		\includegraphics[width=\textwidth]{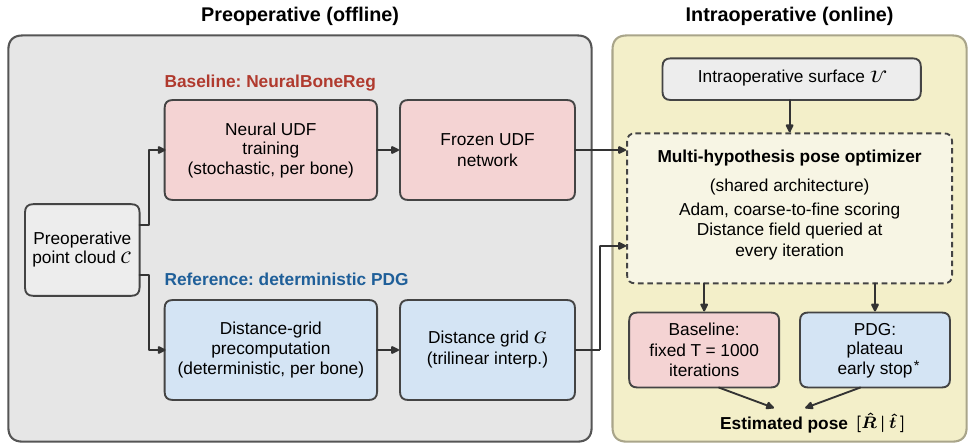}
		\vspace{-6pt}
		\caption{Registration pipeline. Before surgery, either a UDF is trained (NeuralBoneReg) or a distance grid is built using a KD-tree (PDG). During surgery, both methods run the same multi-hypothesis optimizer. For grid variants, plateau-based early stopping is used on SpineDepth and UltraBonesHip. The Baseline, in contrast, runs for the full iteration budget. Early stopping (*) is not used on UltraBones100k.}
		\label{fig:pipeline}
	\end{figure}
	
	Compared with NeuralBoneReg~\citep{wu2026neuralbonereg}, the distance field used to score poses is changed, and the grid variants also use a different stopping rule (Fig.~\ref{fig:pipeline}).
	
	\subsection{Baseline}\label{sec:prelim}
	The preoperative and intraoperative point clouds are denoted by $\mathcal{C}$ and $\mathcal{U}$, respectively. Both clouds are normalized using the centroid and bounding-box diagonal $\ell$ (in \si{mm}) computed from the preoperative cloud. A UDF $d:\mathbb{R}^3\to\mathbb{R}_{\ge0}$ is fitted to $\mathcal{C}$.
	
	NeuralBoneReg then applies Adam~\citep{kingma2014adam} for $T=1000$ iterations to optimize multiple pose hypotheses. All hypotheses are first evaluated in the coarse stage, and the top-$K_h$ candidates (the default value of the reference implementation) are then refined in the fine stage. The hypothesis with the lowest score found during optimization is selected. The reference implementation was used with the default settings~\citep{wu2026neuralbonereg}. Here, UltraBoneUDF~\citep{wu2026ultraboneudf} is responsible for training NeuralUDF, and NeuralReg optimizes the pose. ``Baseline'' refers to this full pipeline. In the Baseline, NeuralReg obtains UDF values by querying the trained network at each iteration. This is referred to as direct UDF.
	
	For each preoperative bone, the checkpoint from a single training run with the reference settings is used. This checkpoint is used in the fixed-checkpoint experiments and provides the reference results in Table~\ref{tab:main}.
	
	\subsection{Precomputed Point-Cloud Distance Grid (PDG)}\label{sec:grid}
	The PDG is built directly from $\mathcal{C}$ and does not use the trained UDF $d$. Before surgery, a regular Cartesian grid is placed over $[-a,a]^3$, where $a=0.6$. A KD-tree is used to find the nearest point in $\mathcal{C}$ to each grid vertex, and the Euclidean distance to it is stored. For a voxel size of $\Delta$, $N=\lceil 2a\ell/\Delta\rceil+1$ grid samples are used along each axis. The grid is denoted by $G\in\mathbb{R}^{N\times N\times N}$. Values between grid vertices are found by trilinear interpolation. 
	
	As in the Go-ICP~\citep{yang2016goicp} implementation\footnote{\url{https://github.com/yangjiaolong/Go-ICP}}, points outside the grid are clipped to its
	boundary and a Euclidean distance term is added, so the distance used to score
	a point $\mathbf{p}$ is
	\begin{equation}
		\tilde d(\mathbf{p}) = \operatorname{interp}\!\big(G,\pi(\mathbf{p})\big) + \lVert\mathbf{p}-\pi(\mathbf{p})\rVert_2, \quad \pi(\mathbf{p})=\operatorname{clip}(\mathbf{p},-a,a).
		\label{eq:grid}
	\end{equation}
	Outside the grid, $\tilde d$ is an upper bound on the distance to $\mathcal{C}$, apart from interpolation error. The added term keeps the gradient non-zero outside the grid and guides a hypothesis back toward the grid. The point $\mathbf{p}$, grid $G$, and distance $\tilde d$ are all in normalized coordinates. Both scoring stages multiply $\tilde d$ by $\ell$ to convert it to millimeters. The interpolation error is at most $(\sqrt{3}/2)\Delta$ (\SI{1.73}{mm} when $\Delta=\SI{2}{mm}$; Appendix~\ref{sec:supp_bound}).
	
	For a given point cloud and voxel size, grid construction is deterministic. Registration is still stochastic: pose hypotheses are initialized randomly, and points are sampled at each iteration. Therefore, PDG results can still change with the optimizer seed.
	
	The voxel size was set to $\Delta=\SI{2}{mm}$ based on tests with several values on the evaluation datasets. The results are reported in Table~\ref{tab:voxel_main}. For UltraBonesHip, constructing a \SI{1}{mm} grid took about 7 times as long as constructing a \SI{2}{mm} grid (Table~\ref{tab:cost}), whereas the \SI{3}{mm} grid produced lower registration accuracy on UltraBones100k (Sec.~\ref{sec:fieldres}). The cached UDF results in Table~\ref{tab:main} use a \SI{1}{mm} grid. This setting gives cached UDF an advantage, as its success rate (SR) was higher with the \SI{1}{mm} grid than with the \SI{2}{mm} grid on all 3 datasets (Sec.~\ref{sec:ablation}).
	
	\subsection{Plateau-Based Early Stopping}\label{sec:early}
	At the start of each registration, $P=4000$ points are drawn from $\mathcal{U}$ and kept fixed for evaluating the stopping condition. The optimizer uses a separate set of points, sampled at every iteration.
	
	The first score check is performed at iteration 250, with subsequent checks every 50 iterations. The score at each check is the lowest combined distance among all hypotheses, computed as in NeuralBoneReg~\citep{wu2026neuralbonereg}. The current score at check $n$ is denoted by $v_n$ and the best score from earlier checks by $v^\star$. The relative improvement at each check is computed as
	\[
	\frac{v^\star-v_n}{\max(v^\star,10^{-12})}.
	\]
	When it falls below $\varepsilon=0.01$, the plateau counter is incremented. A larger improvement resets the counter to zero. Non-finite scores are ignored.
	
	At least 350 iterations are required before stopping. After that point, 2 consecutive checks without sufficient improvement ($\kappa=2$) are enough to end a run.
	
	The same stopping rule was applied to cached UDF and PDG. Runs stopped after an average of 404 iterations on SpineDepth and 364 on UltraBonesHip, rather than reaching the 1000-iteration limit. Further implementation details are provided in Appendix~\ref{sec:supp_early}.
	
	\subsection{Evaluation Protocol}\label{sec:protocol}
	
	The experiments covered 3 datasets. SpineDepth~\citep{spinedepth,liebmann2024automatic} contains 70 CT--RGB-D cases from specimens 2--8, covering lumbar levels L1--L5 and 2 camera views. UltraBonesHip~\citep{wu2026neuralbonereg} contains 15 CT--ultrasound cases from 5 specimens, with each specimen represented by its left femur, right femur, and pelvis. The third dataset, UltraBones100k~\citep{wu2025ultrabones100k}, comprises 28 CT--ultrasound cases from 14 specimens, covering the fibula and tibia. The data and preprocessing procedure described in~\citep{wu2026neuralbonereg} were followed. Throughout the paper, $S_n$ denotes specimen~$n$.
	
	Each case was evaluated under 20 randomly generated rigid perturbations of $\mathcal{U}$, except in the crossed design, which used 10. Each Euler angle was sampled uniformly from $[-180^\circ,180^\circ]$ and each translation component from \SIrange{-500}{500}{mm}. The perturbations were kept identical across methods by using the same perturbation seeds. Optimizer seeds for the Baseline and grid variants were assigned using the same formula. This did not produce identical random sequences, however, because the 2 implementations consumed random numbers differently.
	
	In the seed-sensitivity experiments, every UDF run used the full 1000 iterations. PDG runs with different optimizer seeds used plateau-based early stopping on SpineDepth and UltraBonesHip. Early stopping was disabled on UltraBones100k after its evaluation results had been examined, so every PDG run on this dataset also completed 1000 iterations. The effect of early stopping across different seeds was not measured.
	
	A registration was counted as successful only when both the relative translation error (RTE) was below \SI{4}{mm} and the relative rotation error (RRE) was below $5^\circ$. The SR is the percentage of registrations satisfying both conditions. NeuralBoneReg uses the same thresholds and calls this measure registration recall (RR)~\citep{wu2026neuralbonereg}.
	
	For paired differences, confidence intervals (CIs) were obtained by bootstrapping cases in clusters, using 5000 resamples. CIs were also computed at the specimen level to account for possible dependence between cases from the same specimen. The number of specimens in the datasets ranges from 5 to 14, which limits the precision of both types of interval. These CIs were therefore used to describe the results rather than to establish statistical significance.
	
	All pose-optimization times were measured on an NVIDIA T4, with GPU synchronization before timing was recorded. Speedups are ratios of mean runtimes measured on the same hardware. Table~\ref{tab:main} also includes multi-start trimmed point-to-point ICP ($S=1000$ starts) as a non-neural baseline.
	
	\subsection{Seed-Sensitivity Experiments and Variance Ratio}\label{sec:seeds}
	
	Six UDFs were trained, changing only the training seed between runs (without caching). All 6 models were tested on the full set of 113 cases. A separate analysis covered 33 cases: 10 SpineDepth cases with benchmark-checkpoint failures, another 10 selected at random, all 5 UltraBonesHip pelvises, and 8 cases from UltraBones100k.
	
	Twenty paired registrations were run per case, keeping the optimizer seed fixed throughout. Macro SR is obtained by averaging the success rates across cases. The variance ratio was used to compare the variation observed across training seeds. For each case, the SR obtained with seed $k$ is denoted by $p_{i,k}$ (as a fraction). The indices $i=1,\ldots,M$ and $k=1,\ldots,K$ denote the case and the seed, respectively. For case $i$, $\bar p_i$ is the mean SR over the $K$ seeds. The unbiased sample variance across the $K$ seeds is calculated as follows~\citep{casella2024statistical}:
	\begin{equation}\label{eq:var}
		s_i^2=\frac{1}{K-1}\sum_{k=1}^{K}(p_{i,k}-\bar p_i)^2.
	\end{equation}
	As a reference, the binomial variance for 20 independent trials is used, with the mean SR as the success probability~\citep{casella2024statistical}:
	\begin{equation}\label{eq:vr}
		\frac{\sigma^2_{\mathrm{between}}}{\sigma^2_{\mathrm{noise}}}
		=\frac{\frac{1}{M}\sum_{i=1}^{M} s_i^2}{\frac{1}{M}\sum_{i=1}^{M}\bar p_i(1-\bar p_i)/20}.
	\end{equation}
	The subscripts refer to variation between seeds and noise from the binomial process. 
	The SR range for each case and the pair-flip rate were also computed. The pair-flip rate is the share of (case, perturbation) pairs whose outcomes differ between 2 seeds, averaged over all pairs of seeds. The mixed rate is the share of (case, perturbation) pairs with at least 1 disagreement among the $K$ seeds. The difference $\delta_k=\mathrm{SR}_{\mathrm{PDG}}-\mathrm{SR}_{\mathrm{UDF},k}$ was also reported. Here, PDG SR was averaged over its 6 optimizer seeds. Cases where the variance ratio needs special treatment are discussed in Appendix~\ref{sec:supp_overview}.
	
	The 8 UltraBones100k cases included the 3 benchmark failures (S6 fibula, S13 fibula, and S13 tibia) and 5 other cases selected without using benchmark-checkpoint failures. In the fixed-checkpoint runs, SR for the 3 selected failure cases was 0--5\%, 40--45\%, and 70--85\%, respectively. Choosing cases based on failures can lead to regression to the mean. These subsets were therefore used to study variation across seeds, not overall SR.
	
	For PDG, the \SI{2}{mm} registrations were repeated on all cases with 6 optimizer seeds, while the perturbations and grid were kept fixed. To study optimizer randomness for the UDF, the benchmark checkpoint was kept fixed and the 33 subset cases were repeated with 3 optimizer seeds. The optimizer seed from the main benchmark runs was not used because those subsets were chosen based on the results of those runs. In the crossed design, each of the 6 UDFs was queried directly, rather than cached, on every case. The design used 6 optimizer seeds, 10 fixed perturbations per case, and 1000 iterations without early stopping (Appendix~\ref{sec:supp_crossed}). For the macro SR $\mathrm{SR}_{u,o}$ of each UDF and optimizer-seed pair, the UDF and optimizer variance components were estimated using expected mean squares for a two-way crossed random-effects design with 1 observation per cell~\citep{searle2009variance}:
	\[
	\sigma^2_{\text{UDF}}=(\mathrm{MS}_{u}-\mathrm{MS}_{r})/6,\qquad
	\sigma^2_{\text{opt}}=(\mathrm{MS}_{o}-\mathrm{MS}_{r})/6,
	\]
	where $\mathrm{MS}_{u}$, $\mathrm{MS}_{o}$, and $\mathrm{MS}_{r}$ are the mean squares for UDFs, optimizer seeds, and residuals, and 6 is the number of UDFs and of optimizer seeds. Negative estimates were set to zero. Whether UDF rankings change across optimizer seeds was checked using Kendall's coefficient of concordance $W$~\citep{kendall1939problem} and pairwise Kendall's $\tau$~\citep{kendall1938new}.
	
	\section{Experimental Results}\label{sec:exp}

	\subsection{Sensitivity to UDF Training Seeds}\label{sec:seedres}
\begin{figure}[!htbp]
		\centering
		\includegraphics[width=\textwidth,height=0.88\textheight,keepaspectratio]{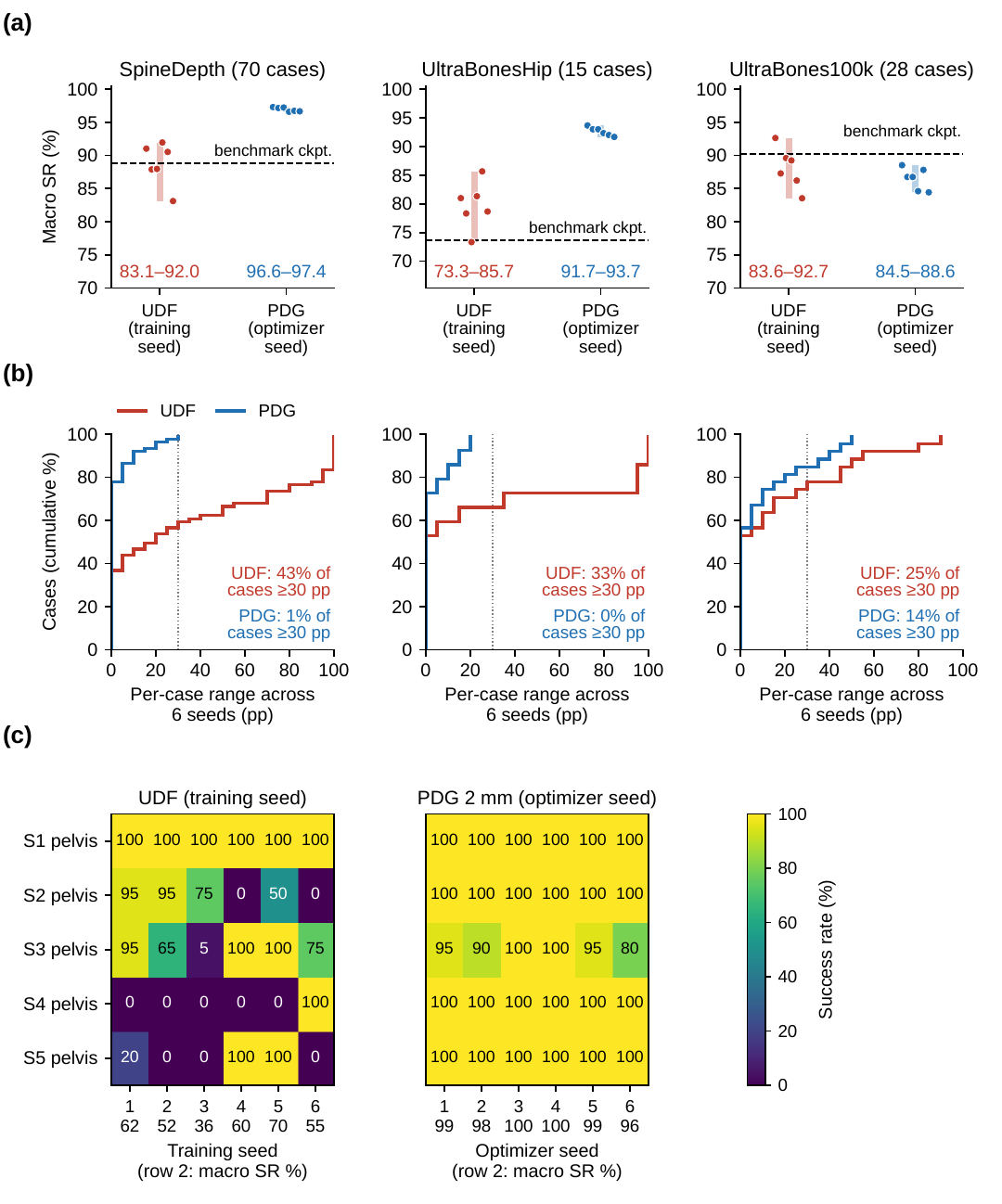}
		\vspace{-14pt}
		\caption{SR across 113 cases for 6 UDF training seeds and 6 PDG optimizer seeds. \textbf{(a)}~Macro SR across seeds, with the seed range shown by the bars and the separate benchmark checkpoint marked by a dashed line. \textbf{(b)}~CDF of the SR range for each case. The dotted line indicates \SI{30}{\pp}. \textbf{(c)}~SR for 5 UltraBonesHip pelvises (20 runs per seed).}
		\label{fig:seed_sensitivity}
	\end{figure}

	UDF results changed across training seeds on SpineDepth and UltraBonesHip (Table~\ref{tab:seed_summary}, Fig.~\ref{fig:seed_sensitivity}). On SpineDepth, changing the UDF training seed caused an SR variation of at least \SI{30}{\pp} in 30 of the 70 cases. For PDG, changing the optimizer seed caused the same level of variation in only 1 case. On UltraBones100k, this occurred in 7 of the 28 UDF cases and 4 of the 28 PDG cases. On this dataset, the macro SR ranges across UDF training seeds and PDG optimizer seeds also overlapped. For 4 of the 5 UltraBonesHip pelvises, the UDF SR range across seeds was at least \SI{80}{\pp}. In specimens 4 and 5, SR was 0\% for some seeds and 100\% for others. Across UDF seeds, 80\% of pelvis perturbations had both successful and failed outcomes, compared with 8\% across PDG seeds (Table~\ref{tab:flip}).
	
	In the selected subsets, at least \SI{30}{\pp} of variation occurred in 8 of 10 failure-prone SpineDepth cases for UDF and 1 of 10 for PDG. On S3 L5 cam1, the UDF SR varied from 0\% to 100\% across the 6 training seeds. PDG achieved 100\% SR with each of the 6 optimizer seeds. On UltraBones100k, at least \SI{30}{\pp} of variation occurred in 2 of 8 UDF cases and 1 of 8 PDG cases (Tables~\ref{tab:supp_spine_failure} and~\ref{tab:supp_ub100k}). 
	
	\begin{table}[t]
		\centering
		\small
		\setlength{\tabcolsep}{4pt}
		\caption{Range of macro SR (\%) across seeds (variance ratio, Eq.~\eqref{eq:vr}, in parentheses). UDF: 6 fields; PDG: \SI{2}{mm} grid, 6 optimizer seeds; fixed ckpt.: benchmark checkpoint, 3 optimizer seeds.}\label{tab:seed_summary}
		\begin{tabular}{lccc}
			\toprule
			Set & UDF training & PDG optimizer & Fixed ckpt., optimizer \\
			& seeds (SR; ratio) & seeds (SR; ratio) & seeds (SR; ratio) \\
			\midrule
			\multicolumn{4}{l}{\emph{Full datasets}} \\
			SpineDepth (70 cases)      & 83.1--92.0 (14.4) & 96.6--97.4 (0.80) & -- \\
			UltraBonesHip (15 cases)   & 73.3--85.7 (12.1) & 91.7--93.7 (1.50) & -- \\
			UltraBones100k (28 cases)  & 83.6--92.7 (5.38) & 84.5--88.6 (1.91) & -- \\
			\midrule
			\multicolumn{4}{l}{\emph{Selected subsets}} \\
			Failure-prone SpineDepth (10) & 46.5--83.0 (10.8) & 83.0--87.5 (0.79) & 56.0--58.5 (0.77) \\
			Random SpineDepth (10)        & 89.0--99.5 (8.65) & 98.0--100.0 (0.94) & 97.0--98.5 (0.76) \\
			UltraBonesHip pelvises (5)    & 36.0--70.0 (18.1) & 96.0--100.0 (1.82) & 40.0--40.0 (undefined) \\
			UltraBones100k (8)       & 68.8--83.1 (6.09) & 67.5--72.5 (1.14) & 76.9--78.8 (0.35) \\
			\bottomrule
		\end{tabular}
	\end{table}
	
	\begin{table}[t]
		\centering\small
		\setlength{\tabcolsep}{3.5pt}
		\caption{Outcome changes across UDF training seeds and PDG optimizer seeds, and PDG$-$UDF SR difference (pair-flip and mixed rates: Sec.~\ref{sec:seeds}). SR is the 6-seed mean. PDG$-$UDF columns: benchmark checkpoint vs.\ the main PDG run (Table~\ref{tab:main}), 6-seed means, and range over UDF seeds.}\label{tab:flip}
		\begin{tabular}{l ccc ccc ccc}
			\toprule
			& \multicolumn{3}{c}{UDF} & \multicolumn{3}{c}{PDG} & \multicolumn{3}{c}{PDG$-$UDF (\si{\pp})} \\
			\cmidrule(lr){2-4}\cmidrule(lr){5-7}\cmidrule(lr){8-10}
			Set & Pair-flip & Mixed & SR (\%) & Pair-flip & Mixed & SR (\%) & Single UDF & Seed-avg. & Range of $\delta_k$ \\
			\midrule
			SpineDepth        & 0.165 & 0.399 & 88.8 & 0.033 & 0.079 & 97.0 & $+8.4$  & $+8.2$  & $+5.0$ to $+13.9$ \\
			UltraBonesHip     & 0.180 & 0.383 & 79.7 & 0.023 & 0.070 & 92.6 & $+19.0$ & $+12.9$ & $+6.9$ to $+19.3$ \\
			\quad pelvis      & 0.374 & 0.800 & 55.8 & 0.027 & 0.080 & 98.7 & $+58.0$ & $+42.8$ & $+28.7$ to $+62.7$ \\
			\quad left femur  & 0.073 & 0.170 & 95.0 & 0.030 & 0.090 & 98.5 & $+11.0$ & $+3.5$  & $-0.5$ to $+7.5$ \\
			\quad right femur & 0.093 & 0.180 & 88.3 & 0.013 & 0.040 & 80.7 & $-12.0$ & $-7.7$  & $-9.3$ to $-6.3$ \\
			UltraBones100k    & 0.111 & 0.259 & 88.1 & 0.096 & 0.211 & 86.5 & $-3.9$  & $-1.6$  & $-6.2$ to $+2.9$ \\
			\bottomrule
		\end{tabular}
	\end{table}
	
	\paragraph{Fixed checkpoint, varying optimizer seed.}
	With the benchmark checkpoint fixed, macro SR differed by at most
	\SI{2.5}{\pp} across the three optimizer seeds
	(Appendix~\ref{sec:supp_fixed}, Table~\ref{tab:fixed_ckpt}). The variance ratios were
	also considerably lower for these optimizer seeds (0.35--0.77) than for
	the UDF training seeds (6.09--18.1).

	\paragraph{Crossed design: UDF training seed $\times$ optimizer seed.}
	In the crossed design (Table~\ref{tab:crossed}), the average within-UDF SR ranges across optimizer seeds were \SI{2.0}{\pp} on SpineDepth, \SI{5.3}{\pp} on UltraBonesHip, and \SI{3.5}{\pp} on UltraBones100k. The SR ranges across UDFs were larger. The estimated UDF variance components were 400, 45, and 26 times the optimizer components, respectively. These ratios are uncertain when the optimizer component is close to zero. UDF rankings were most stable on SpineDepth, next most stable on UltraBones100k, and least stable on UltraBonesHip. Per-UDF results are given in Appendix~\ref{sec:supp_crossed}.
	
	\begin{table}[t]
		\centering\small
		\setlength{\tabcolsep}{4pt}
		\caption{Crossed evaluation of 6 UDF training seeds and 6 optimizer seeds, using the same 10 perturbations per case. Within-UDF and between-UDF ranges are the average SR ranges across optimizer and UDF seeds, respectively. Variance components estimate the effects of UDF training and optimizer seeds; $W$ and $\tau$ measure ranking consistency across optimizer seeds.}\label{tab:crossed}
		\begin{tabular}{lcccccc}
			\toprule
			Dataset (cases) & \makecell{Within-UDF\\range (\si{\pp})} & \makecell{Between-UDF\\range (\si{\pp})} & $\sigma^2_{\text{UDF}}$ & $\sigma^2_{\text{opt}}$ & $W$ & $\tau$ range \\
			\midrule
			SpineDepth (70)    & 2.0 & 9.6  & 11.9 & 0.03 & 0.95 & 0.73--1.00 \\
			UltraBonesHip (15) & 5.3 & 11.7 & 13.6 & 0.30 & 0.73 & 0.23--0.97 \\
			UltraBones100k (28)& 3.5 & 7.6  & 7.2  & 0.28 & 0.88 & 0.47--0.97 \\
			\bottomrule
		\end{tabular}
	\end{table}

	\subsection{Distance Grid versus Learned UDF}\label{sec:fieldres}
	
	\begin{table}[t]
		\centering
		\caption{Benchmark results. $\Delta$SR is the paired SR difference relative to the Baseline. The 95\% CI is based on a case-cluster bootstrap and does not account for variation across UDF training seeds. Cached UDF uses a \SI{1}{mm} grid and PDG a \SI{2}{mm} grid, with different stopping rules (Table~\ref{tab:ablation}). $^\ast$CPU time is not comparable with GPU time.}\label{tab:main}
		\begin{tabular}{l S[table-format=2.1] c S[table-format=3.2] S[table-format=2.2]}
			\toprule
			Method & {SR (\%)} & {$\Delta$SR [95\,\% CI]} & {Time (s)} & {Speedup ($\times$)} \\
			\midrule
			\multicolumn{5}{l}{\textit{SpineDepth}}\\
			Baseline (NeuralBoneReg)  & 88.8 & {--} & 48.76 & 1.00 \\
			Cached UDF, \SI{1}{mm}, early stop    & 92.4 & $+3.64$ [$-1.36, +9.07$] &  3.89 & 12.55 \\
			PDG, \SI{2}{mm} & 97.1 & $+8.36$ [$+3.21, +14.14$] &  3.95 & 12.35 \\
			ICP, $S=1000$ (CPU)$^\ast$ & 65.3 & $-23.50$ [$-34.64, -12.64$] & 56.08 & {--} \\
			\midrule
			\multicolumn{5}{l}{\textit{UltraBonesHip}}\\
			Baseline (NeuralBoneReg)  & 73.7 & {--} & 105.08 & 1.00 \\
			Cached UDF, \SI{1}{mm}, early stop    & 75.7 & $+2.00$ [$-3.00, +9.00$] &   6.22 & 16.91 \\
			PDG, \SI{2}{mm} & 92.7 & $+19.00$ [$-2.34, +42.33$] &  4.95 & 21.22 \\
			ICP, $S=1000$ (CPU)$^\ast$ & 30.3 & $-43.33$ [$-63.67, -20.33$] & 52.74 & {--} \\
			\midrule
			\multicolumn{5}{l}{\textit{UltraBones100k}}\\
			Baseline (NeuralBoneReg)  & 90.2 & {--} & 51.03 & 1.00 \\
			Cached UDF, \SI{1}{mm}, 1000 iter      & 89.1 & $-1.07$ [$-3.57, +1.79$] & 10.96 & 4.66 \\
			PDG, \SI{2}{mm}         & 86.3 & $-3.93$ [$-8.39, 0.00$] & 10.25 & 4.98 \\
			ICP, $S=1000$ (CPU)$^\ast$ & 31.2 & $-58.93$ [$-71.43, -45.71$] & 50.30 & {--} \\
			\bottomrule
		\end{tabular}
	\end{table}

	\paragraph{SpineDepth.}
	On SpineDepth, the cached UDF at \SI{1}{mm}, combined with early stopping, achieved a 92.4\% SR, an increase of \SI{3.64}{\pp} (case-level CI: [$-1.36$, $+9.07$]). With the \SI{2}{mm} PDG, the SR increased to 97.1\%, an improvement of \SI{8.36}{\pp} (case-level CI: [$+3.21$, $+14.14$]; specimen-level CI: [$+3.14$, $+13.50$]). PDG outperformed the 6 UDFs by an average of \SI{8.2}{\pp}. The ablation results indicate that interpolation, caching, and early stopping alone do not explain this gain (Table~\ref{tab:ablation}).
	
\begin{figure}[!t]
		\centering
		\includegraphics[width=\textwidth]{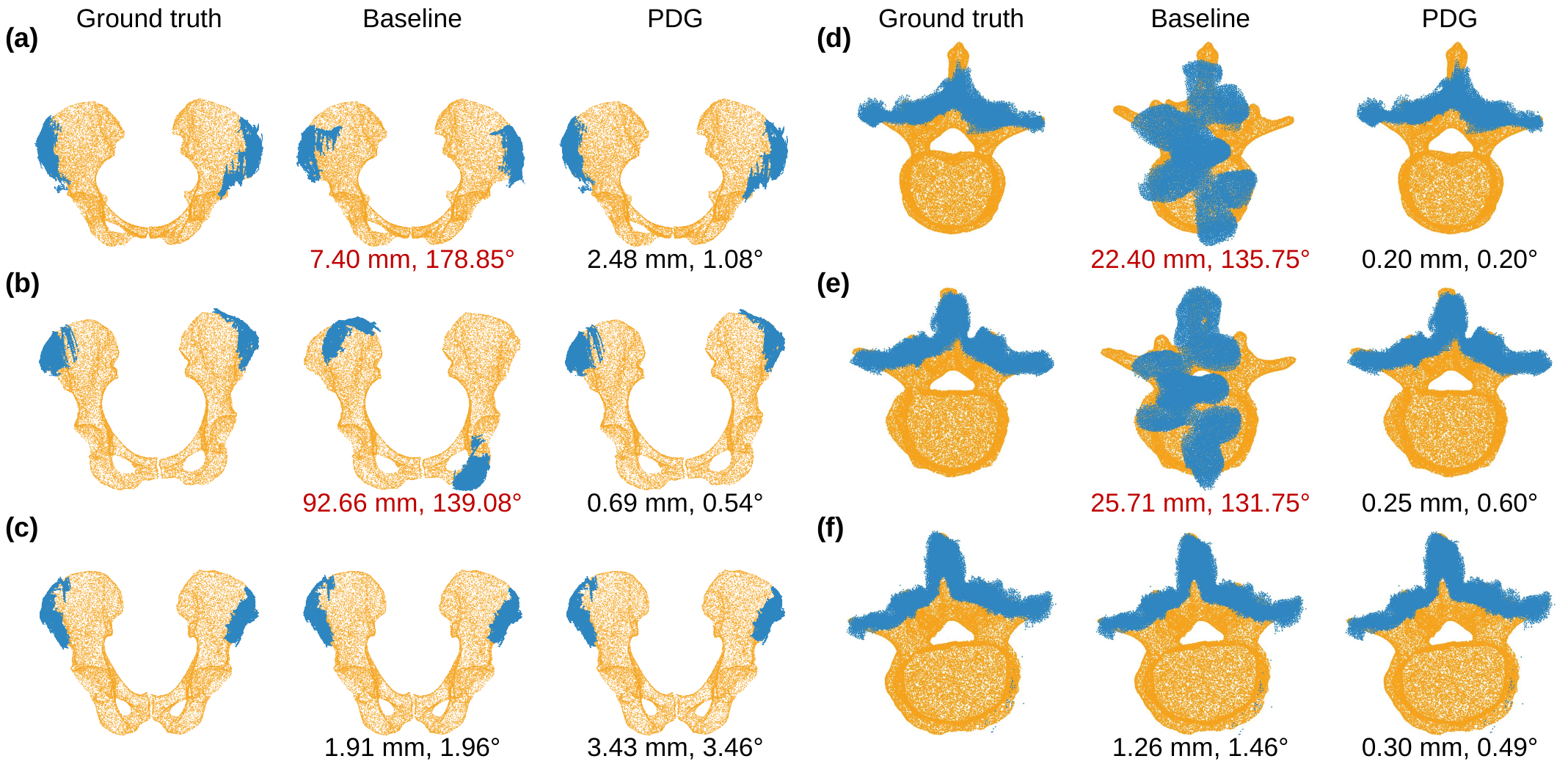}
		\vspace{-6pt}
		\caption{Registration results for 3 UltraBonesHip pelvises (a--c) and 3 SpineDepth vertebrae (d--f). Each example includes the ground truth and the results obtained with the Baseline and PDG. The RTE and RRE values are given below the corresponding results. Red marks failed Baseline registrations. The preoperative model is orange; the intraoperative surface is blue.}
		\label{fig:qualitative}
	\end{figure}

	\paragraph{UltraBonesHip.}
	On UltraBonesHip, PDG SR was 92.7\%, compared with 73.7\% for the Baseline (+\SI{19.00}{\pp}). The PDG pipeline was $21.22\times$ faster. The case-level CI included zero, while the specimen-level CI did not ([+6.00, +32.00]). Most of the gain came from the 5 pelvises: successful registrations increased from 40/100 to 98/100 (Table~\ref{tab:hip}). The overall femur SR was similar for the 2 methods (90.5\% for the Baseline and 90.0\% for PDG; 88.5--91.0\% across PDG optimizer seeds), but results differed by side (Table~\ref{tab:flip}). Fig.~\ref{fig:qualitative} shows examples from both methods.
	
	\begin{table}[t]
		\centering
		\caption{UltraBonesHip SR (\%) by specimen for the Baseline and \SI{2}{mm} PDG. ``All 3 bones'' includes the pelvis and both femurs (60 registrations per specimen); ``Pelvis only'' includes 20.}\label{tab:hip}
		\begin{tabular}{l S[table-format=3.1] S[table-format=3.1] @{\hspace{14pt}} S[table-format=3.1] S[table-format=3.1]}
			\toprule
			& \multicolumn{2}{c}{All 3 bones} & \multicolumn{2}{c}{Pelvis only} \\
			\cmidrule(lr){2-3}\cmidrule(lr){4-5}
			Specimen & {Baseline} & {PDG} & {Baseline} & {PDG} \\
			\midrule
			1 & 100.0 & 100.0 & 100.0 & 100.0 \\
			2 &  35.0 &  66.7 &   0.0 & 100.0 \\
			3 &  66.7 &  96.7 &   0.0 &  90.0 \\
			4 &  66.7 & 100.0 &   0.0 & 100.0 \\
			5 & 100.0 & 100.0 & 100.0 & 100.0 \\
			\midrule
			Pooled &  73.7 &  92.7 &  40.0 &  98.0 \\
			\bottomrule
		\end{tabular}
	\end{table}
	
	\paragraph{UltraBones100k.}
	On UltraBones100k, the Baseline yielded an SR of 90.2\%, compared with
	86.3\% for PDG. The specimen-level confidence interval for the difference
	extended from $-8.59$ to $0.00$. Changing the grid resolution to
	\SI{1}{mm} did not lead to an improvement over the Baseline, while the
	\SI{3}{mm} grid resulted in a further reduction in SR
	(Table~\ref{tab:voxel_main}). This reduction was larger than the
	run-to-run variation observed for PDG (\SI{4.1}{\pp}); no other change
	exceeded this variation (Table~\ref{tab:seed_summary}). The SR was below
	70\% in 6 PDG cases and 4 Baseline cases. In most failed cases, the errors
	were only slightly above the success limits. When the limits were doubled
	to \SI{8}{mm} and $10^\circ$, SR reached 100.0\% for the six UDF seeds and
	99.3\% for PDG (pooled over all 6 seeds each). The 22 PDG registrations
	that exceeded these limits all involved fibulas, accounting for 1.3\% of
	fibula registrations. Among PDG failures, 98.0\% had an RTE of at least
	\SI{4}{mm}, while their RRE remained below $5^\circ$
	(Appendix~\ref{sec:supp_cont}).
	
	\begin{table}[t]
		\centering\small
		\setlength{\tabcolsep}{6pt}
		\caption{PDG SR (\%) by voxel size. SpineDepth \SI{1}{mm} and \SI{3}{mm} come from an earlier run; times and speedups are in Table~\ref{tab:voxel_sr}.}\label{tab:voxel_main}
		\begin{tabular}{l cccc}
			\toprule
			Dataset & Baseline & PDG \SI{1}{mm} & PDG \SI{2}{mm} & PDG \SI{3}{mm} \\
			\midrule
			SpineDepth     & 88.8 & 97.7 & 97.1 & 97.0 \\
			UltraBonesHip  & 73.7 & 92.0 & 92.7 & 91.0 \\
			UltraBones100k & 90.2 & 89.6 & 86.3 & 78.4 \\
			\bottomrule
		\end{tabular}
	\end{table}

\begin{figure}[!t]
		\centering
		\includegraphics[width=\textwidth]{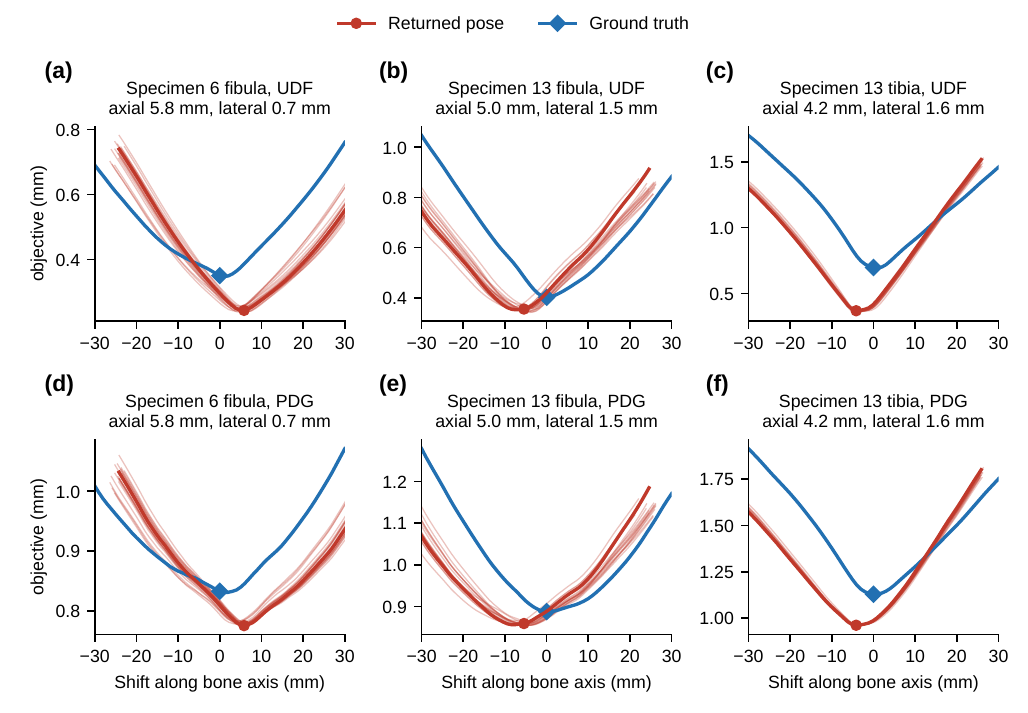}
		\vspace{-14pt}
		\caption{Axial objective scans for 3 failed \SI{2}{mm} PDG cases on UltraBones100k (S6 fibula, S13 fibula, S13 tibia), using 1 optimizer seed (50 failed runs in total). The intraoperative cloud was shifted along the bone axis in \SI{1}{mm} steps over $\pm\SI{30}{mm}$. Panels (a)--(c) show the UDF and (d)--(f) the PDG, evaluated at the same returned poses. Thin lines show runs; bold lines show medians. Markers indicate returned and ground-truth poses.}
		\label{fig:axial}
	\end{figure}

	\paragraph{Axial failures and objective analysis.}
	Across 6 optimizer seeds, the 3 UltraBones100k cases with the lowest performance had mean PDG SRs of 4.2\%, 15.8\%, and 35.0\%. In failed runs, the centroid error across the 3 cases ranged from \SIrange{4.2}{5.8}{mm} along the bone's first principal axis. Along the other 2 directions, it ranged from \SIrange{0.7}{1.6}{mm} (Fig.~\ref{fig:axial}). In all 50 failures shown, the returned pose received a lower PDG objective score than the ground-truth pose. In a rerun with 46 failures, the returned pose also had a lower score for all 6 tested representations (Fig.~\ref{fig:rescore}, Appendix~\ref{sec:supp_rescore}; Table~\ref{tab:rescore}, Appendix~\ref{sec:supp_tables}). UDF registration failed on some of the same cases. This occurred with all 6 training seeds for S6 fibula and 5 of the 6 seeds for S13 fibula. PDG had a lower SR than the benchmark checkpoint on S13 fibula and S13 tibia.
	
	\paragraph{Preoperative cost and memory.}
	At \SI{2}{mm}, the PDG build time was shorter than UDF training on SpineDepth and, on average, on UltraBonesHip (Table~\ref{tab:cost}). The median build time for a pelvis was \SI{31.1}{s}. For the thin bones in UltraBones100k, the PDG build time was longer than UDF training. Building a \SI{1}{mm} grid also took longer than UDF training on UltraBonesHip and UltraBones100k. The grid contains $N^3$ values, so memory consumption increases cubically as $\ell/\Delta$ increases. For UltraBones100k, voxels within \SI{10}{mm} of the surface account for just 0.7\% of the grid (Table~\ref{tab:memgrid}, Appendix~\ref{sec:supp_tables}). PDG and cached UDF used similar amounts of memory during registration. Direct UDF queries used 6--21 times as much memory as PDG. This difference was largely due to caching. UDF training had a separate memory cost, with peak usage below \SI{90}{\MB}.
	
	\begin{table}[t]
		\centering\small
		\setlength{\tabcolsep}{3pt}
		\caption{Preoperative runtime (s; mean across bones), UDF training time (range in parentheses), and peak GPU memory. All measurements were obtained using a T4 GPU and 4 CPU cores. PDG build time was measured on the CPU. Memory was measured for the largest-$\ell$ bone in each dataset (SpineDepth L5, UltraBonesHip pelvis, and UltraBones100k tibia). It was recorded in a separate process after 50 warm-up iterations, excluding the \SI{300}{\MB} CUDA context. Direct refers to per-iteration UDF queries, Cached to the \SI{2}{mm} UDF grid.}\label{tab:cost}
		\begin{tabular}{l c ccc @{\hspace{10pt}} cc ccc}
			\toprule
			& \multicolumn{4}{c}{Time (s)} & \multicolumn{5}{c}{Peak GPU memory (\si{\MB})} \\
			\cmidrule(lr){2-5}\cmidrule(lr){6-10}
			& UDF & \multicolumn{3}{c}{PDG build (voxel size)} & Direct & Cached & \multicolumn{3}{c}{PDG (voxel size)} \\
			\cmidrule(lr){3-5}\cmidrule(lr){8-10}
			Dataset & Training & \SI{1}{mm} & \SI{2}{mm} & \SI{3}{mm} & UDF & UDF (\SI{2}{mm}) & \SI{1}{mm} & \SI{2}{mm} & \SI{3}{mm} \\
			\midrule
			SpineDepth     & 264 (260--272) & 10.1 & 1.5  & 0.4  & 1324 & 149 & 157 & 150 & 148 \\
			UltraBonesHip  & 270 (259--281) & 300  & 42.6 & 12.6 & 6352 & 298 & 483 & 300 & 280 \\
			UltraBones100k & 264 (256--272) & 2211 & 297  & 89.8 & 1326 & 214 & 651 & 215 & 169 \\
			\bottomrule
		\end{tabular}
	\end{table}
	
	\subsection{Matched-Spacing Ablation}\label{sec:ablation}
	The full pipelines in Table~\ref{tab:main} use different voxel sizes and stopping rules. The benchmark checkpoint and PDG were therefore also compared on the same \SI{2}{mm} grid, with the same perturbations and lookup code (including the same extension outside the grid). Both methods used 1000 iterations. Plateau-based early stopping was also tested on SpineDepth and UltraBonesHip.

	\begin{table}[t]
		\centering
		\small
		\setlength{\tabcolsep}{4pt}
		\caption{Matched-spacing ablation of direct UDF, cached UDF, and PDG; cached UDF and PDG use the same \SI{2}{mm} grid. SR is reported for 1000 iterations (Full) and plateau-based early stopping (Early). Speedups are ratios of mean optimization times; PDG vs.\ cached uses 1000 iterations for both, and Early vs.\ full is for PDG. A dash means early stopping was not tested. The Direct UDF values in Table~\ref{tab:main} are taken from the Baseline run. Cached UDF and PDG, however, were evaluated in separate ablation runs, so their SR values may differ slightly between the tables.}\label{tab:ablation}
		\begin{tabular}{l c cc cc ccc}
			\toprule
			& \multicolumn{5}{c}{SR (\%)} & \multicolumn{3}{c}{Speedup ($\times$)} \\
			\cmidrule(lr){2-6}\cmidrule(lr){7-9}
			& Direct & \multicolumn{2}{c}{Cached UDF} & \multicolumn{2}{c}{PDG} & Cached & PDG & Early \\
			\cmidrule(lr){3-4}\cmidrule(lr){5-6}
			Dataset & Full & Full & Early & Full & Early & vs.\ direct & vs.\ cached & vs.\ full \\
			\midrule
			SpineDepth & 88.8 & 89.6 & 89.3 & 97.3 & 97.1 & 5.10 & 1.00 & 2.42 \\
			UltraBonesHip        & 73.7 & 72.3 & 70.7 & 92.7 & 92.3 & 8.02 & 1.00 & 2.66 \\
			UltraBones100k       & 90.2 & 88.4 & --   & 87.3 & --   & 5.04 & 1.00 & --   \\
			\bottomrule
		\end{tabular}
	\end{table}

	\paragraph{Accuracy.}
	At the same grid spacing and iteration count, PDG outperformed cached UDF by \SI{7.7}{\pp} on SpineDepth and \SI{20.4}{\pp} on UltraBonesHip. When early stopping was enabled, these differences were \SI{7.8}{\pp} and \SI{21.6}{\pp}, respectively. The effect of caching on SR varied across datasets. On SpineDepth, SR was \SI{0.8}{\pp} higher. In contrast, it was lower on UltraBonesHip and UltraBones100k by \SI{1.4}{\pp} and \SI{1.8}{\pp}, respectively. Voxel size had a more noticeable effect on cached UDF for the first 2 datasets. The \SI{1}{mm} grid gave \SI{3.1}{\pp} higher SR than the \SI{2}{mm} grid on SpineDepth and \SI{5.0}{\pp} higher SR on UltraBonesHip. This was not true in every case: there were cases in which the \SI{2}{mm} grid performed equally well or better. UltraBones100k showed a different result from the other 2 datasets. Cached UDF had an SR \SI{1.1}{\pp} higher than PDG. At the case level, PDG gave better results in 6 of the 28 cases and worse results in 6.
	
	Cached UDF and PDG had the same per-iteration times on each dataset: \SI{9.56}{ms} on SpineDepth, \SI{13.11}{ms} on UltraBonesHip, and \SI{10.12}{ms} on UltraBones100k. The shorter total runtimes resulted from caching and early stopping. 
	
	\section{Discussion}\label{sec:disc}
	
	\subsection{Training-Seed Sensitivity Across Anatomies}
	The benchmark checkpoint is one possible result among the different UDF training seeds. The outcome of the comparison with PDG varied across seeds. On UltraBonesHip, the checkpoint SR was 73.7\%, below the mean of the 6 UDFs (79.7\%). This explains why the PDG gain against the single checkpoint (+\SI{19.0}{\pp}) was larger than the gain averaged across seeds (+\SI{12.9}{\pp}). Although PDG results varied less across runs, PDG was not always better. PDG achieved a higher SR than all six UDFs on SpineDepth. The results were different on the full UltraBones100k dataset, where the Baseline outperformed PDG by \SI{3.9}{\pp}. However, the average difference across the six UDF seeds was only \SI{1.6}{\pp}, and its direction varied depending on the seed. The selected 8-case UltraBones100k subset also favored UDF (74.3\% vs.\ 69.4\%), but it includes 3 cases that failed with the benchmark checkpoint.
	
	\subsection{Limitations}
	The datasets are small, and the method has not yet been tested in clinical practice. Although PDG changes the distance representation, it leaves the registration objective unchanged.
	The causes of failure on the tibia and fibula cases remain unclear. Approximate symmetry along the bone axis is one possible explanation. The rescoring analysis was limited to 3 selected cases, a single optimizer seed, and translation offsets. It also could not determine whether the failures resulted from geometric ambiguity or errors in the reference pose.
	
	The quantitative estimates should also be viewed in light of the number of seeds tested: 6 for UDF training and 6 for PDG optimization. Both the voxel size and the decision to disable early stopping on UltraBones100k were based on the evaluation results. A cubic grid is inefficient for long, narrow bones because much of its volume contains no useful data. Bone-aligned and sparse grids were not investigated in this work and remain possible directions for future study. Finally, GPU memory usage was checked on only a subset of cases. This work did not investigate why UDF results varied across training seeds or whether errors near the surface contributed to this variation.

	\section{Conclusion and Future Work}\label{sec:concl}
	We investigated whether evaluating NeuralBoneReg with one trained network is sufficient to characterize its performance. The choice of training seed for UDF had a clear effect on the registration results of NeuralBoneReg. Changing only the training seed shifted the success rate by 8.9 to \SI{12.4}{\pp} across the three datasets. The effect was largest for the UltraBonesHip pelvises. The optimizer seed had a smaller influence on the results than the training seed. Consequently, evaluating the learned method with a single trained network may not provide a representative assessment of its performance, making experiments with multiple training seeds necessary. The comparison between the two approaches also depended on the dataset. With the benchmark checkpoint, the distance grid raised the success rate from 88.8\% to 97.1\% on SpineDepth and from 73.7\% to 92.7\% on UltraBonesHip, while the learned UDF was slightly better on UltraBones100k. Unlike the learned UDF, the distance grid is generated directly from the input point cloud and requires no network training. Its results are therefore independent of the training seed. A training-free grid can thus be a simple and more consistent alternative to a learned distance field.
	
	The runtime experiments revealed a different aspect of the comparison. With the same grid spacing, both methods took the same time per iteration. The difference in total runtime was due to caching and early stopping. However, the grid also comes with a computational cost. It requires additional time to build and occupies memory, with both costs increasing substantially for longer bones. This makes the grid less attractive when working with large or elongated structures. The grid avoids training-seed dependence, but the time required to generate it varies with bone length.
	
	Some tibia and fibula failures are still difficult to explain. In the examined cases, incorrect poses received lower scores than the reference pose, suggesting that a more accurate distance field may not be enough to resolve these failures. The reference poses should therefore be checked through repeated annotations. Surface normals and the estimation of multiple candidate poses may help with axial ambiguity. The approximate symmetry of human bones could also provide useful information. Robust loss functions may improve registration when point clouds are noisy or incomplete. Using sparse grids or aligning the grid with the bone could shorten preprocessing. Further evaluation on larger clinical datasets is also necessary before considering surgical applications.

	\subsubsection*{Ethics Statement}
	This study re-analyzes previously published, publicly available human ex-vivo datasets: SpineDepth~\citep{spinedepth}, UltraBones100k~\citep{wu2025ultrabones100k}, and UltraBonesHip~\citep{wu2026neuralbonereg}. No new data from humans or animals were collected, so no additional ethical approval was needed. Informed consent did not apply because only previously published data were used. The Zurich Cantonal Ethical Committee had approved the original collection of UltraBonesHip data (BASEC Nr.\ 2023-01652)~\citep{wu2026neuralbonereg}.
	
	\subsubsection*{Data and Code Availability}
	All datasets used in this study are publicly available from the repositories cited in this paper. SpineDepth and UltraBones100k were used under the terms and licenses listed by their repositories. UltraBonesHip was used in the form released with~\citep{wu2026neuralbonereg}. The code is available at \url{https://github.com/HamedAV/pdg-neuralbonereg}.
	
	\bibliographystyle{IEEEtran}
	\bibliography{main}
	
	\clearpage
	\appendix
	
	\section{Early-Stopping Implementation Details}\label{sec:supp_early}
	A score above the best score seen so far does not count as an improvement. The minimum denominator in the relative-change calculation is needed because the best score may be zero.
	The $P=4000$ points are selected using a separate random-number generator. This prevents subset selection from consuming the random numbers used for hypothesis initialization and mini-batch sampling. For each run, the optimizer seed is calculated from the seed base, case index, and run index. The perturbation seed is not involved in this calculation.

	\section{Per-Case Results and Variance-Ratio Details}\label{sec:supp_overview}
	The variance ratio (Eq.~\eqref{eq:vr}) cannot be calculated when every per-case mean rate $\bar p_i$ equals either 0 or 1. The ratio can be below 1 because all seeds use the same 20 perturbations. The pair-flip rates in Table~\ref{tab:flip} can still be calculated in these cases and do not depend on the binomial reference.
	
	\begin{table}[H]
		\centering
		\footnotesize
		\setlength{\tabcolsep}{2pt}
		\renewcommand{\arraystretch}{1.3}
		\caption{SR (\%) across 20 perturbations for 10 failure-prone SpineDepth cases. UDF uses 6 training seeds; PDG uses a \SI{2}{mm} grid and 6 optimizer seeds.}\label{tab:supp_spine_failure}
		\begin{tabular}{l cccccc c@{\hspace{5pt}}| cccccc c}
			\toprule
			& \multicolumn{7}{c@{\hspace{5pt}}|}{UDF (training seed)} & \multicolumn{7}{c}{PDG \SI{2}{mm} (optimizer seed)} \\
			Case & 1 & 2 & 3 & 4 & 5 & 6 & Range & 1 & 2 & 3 & 4 & 5 & 6 & Range \\
			\midrule
			S3 L3 cam0 &  30 &   0 &  20 &  25 &  30 &  25 &  30 &  35 &  30 &  30 &  10 &  20 &  15 &  25 \\
			S3 L5 cam1 &  30 & 100 & 100 &   5 &   0 &  35 & 100 & 100 & 100 & 100 & 100 & 100 & 100 &   0 \\
			S4 L4 cam0 & 100 & 100 & 100 & 100 & 100 & 100 &   0 & 100 & 100 & 100 & 100 & 100 & 100 &   0 \\
			S5 L4 cam0 & 100 &  70 & 100 &  65 &  35 &   0 & 100 & 100 & 100 & 100 & 100 & 100 & 100 &   0 \\
			S6 L4 cam0 & 100 &  90 &  45 & 100 & 100 &   0 & 100 & 100 & 100 & 100 & 100 & 100 & 100 &   0 \\
			S7 L1 cam1 & 100 &  65 & 100 &   0 &  70 &   0 & 100 &  80 &  75 &  90 &  80 &  80 &  60 &  30 \\
			S7 L4 cam1 & 100 & 100 & 100 & 100 &  50 &  90 &  50 &  95 & 100 & 100 & 100 & 100 & 100 &   5 \\
			S8 L1 cam0 &  95 &  60 &  45 &  85 &  95 &  60 &  50 & 100 &  90 &  95 &  90 &  95 &  95 &  10 \\
			S8 L1 cam1 &  75 &  60 &  25 &  80 &  95 &  55 &  70 &  60 &  65 &  60 &  50 &  50 &  65 &  15 \\
			S8 L2 cam1 & 100 &  85 & 100 &  85 & 100 & 100 &  15 & 100 & 100 & 100 & 100 & 100 & 100 &   0 \\
			\midrule
			Macro SR (\%)   & 83.0 & 73.0 & 73.5 & 64.5 & 67.5 & 46.5 & -- & 87.0 & 86.0 & 87.5 & 83.0 & 84.5 & 83.5 & -- \\
			\midrule
			Cases with range $\ge\SI{30}{\pp}$          & \multicolumn{7}{c@{\hspace{5pt}}|}{8/10} & \multicolumn{7}{c}{1/10} \\
			Variance ratio      & \multicolumn{7}{c@{\hspace{5pt}}|}{10.8} & \multicolumn{7}{c}{0.79} \\
			\bottomrule
		\end{tabular}
	\end{table}
	
	\begin{table}[H]
		\centering
		\scriptsize
		\setlength{\tabcolsep}{1.8pt}
		\renewcommand{\arraystretch}{1.3}
		\caption{SR (\%) across 20 runs for 8 selected UltraBones100k cases. UDF uses 6 training seeds; the benchmark checkpoint uses 3 optimizer seeds; PDG uses 6 optimizer seeds. S2, S4, and S9 tibia are omitted because every seed achieved 100\% SR, but they remain in macro SR.}\label{tab:supp_ub100k}
		\begin{tabular}{l cccccc @{\hspace{6pt}} c @{\hspace{14pt}} ccc @{\hspace{6pt}} c @{\hspace{14pt}} cccccc @{\hspace{6pt}} c}
			\toprule
			& \multicolumn{7}{c}{UDF (training seed)} & \multicolumn{4}{c}{Benchmark ckpt. (opt.\ seed)} & \multicolumn{7}{c}{PDG \SI{2}{mm} (optimizer seed)} \\
			\cmidrule(r{4pt}){2-8}\cmidrule(lr{4pt}){9-12}\cmidrule(l{4pt}){13-19}
			Case & 1 & 2 & 3 & 4 & 5 & 6 & Range & 1 & 2 & 3 & Range & 1 & 2 & 3 & 4 & 5 & 6 & Range \\
			\midrule
			S6 fibula &   0 &   0 &   0 &   0 &  10 &  10 &  10 &   5 &   5 &   0 &   5 &   0 &   0 &   5 &   0 &  15 &   5 &  15 \\
			S6 tibia & 100 & 100 &  90 & 100 & 100 & 100 &  10 &  95 & 100 & 100 &   5 & 100 & 100 & 100 & 100 & 100 & 100 &   0 \\
			S11 tibia & 100 & 100 & 100 & 100 & 100 & 100 &   0 & 100 & 100 & 100 &   0 & 100 & 100 & 100 & 100 & 100 & 100 &   0 \\
			S13 fibula & 100 &  10 &  20 &  20 &  15 &  15 &  90 &  45 &  40 &  45 &   5 &  20 &  15 &  10 &   5 &  25 &  20 &  20 \\
			S13 tibia &  65 &  40 &  85 &  50 &  75 &  60 &  45 &  70 &  85 &  75 &  15 &  50 &  35 &  30 &  40 &  40 &  15 &  35 \\
			\midrule
			Macro SR (\%) & 83.1 & 68.8 & 74.4 & 71.2 & 75.0 & 73.1 & -- & 76.9 & 78.8 & 77.5 & -- & 71.2 & 68.8 & 68.1 & 68.1 & 72.5 & 67.5 & -- \\
			\midrule
			Cases with range $\ge\SI{30}{\pp}$ & \multicolumn{7}{c}{2/8} & \multicolumn{4}{c}{0/8} & \multicolumn{7}{c}{1/8} \\
			Variance ratio & \multicolumn{7}{c}{6.09} & \multicolumn{4}{c}{0.35} & \multicolumn{7}{c}{1.14} \\
			\bottomrule
		\end{tabular}
	\end{table}
	
	\section{Interpolation Error Bound}\label{sec:supp_bound}
	The point $\mathbf{p}$ lies in one of the grid cells. Let $\mathbf{v}_i$ denote the 8 cell vertices, with $w_i$ as their corresponding weights. Each weight is nonnegative, and they satisfy \[
	\sum_i w_i=1,\qquad \sum_i w_i\mathbf{v}_i=\mathbf{p}.
	\]
	For axis $k$, denote the position of $\mathbf{p}$ relative to the cell by $t_k\in[0,1]$. Thus,
	\[
	\sum_i 	w_i\lVert\mathbf{v}_i-\mathbf{p}\rVert^2=\Delta^2\sum_{k=1}^{3}t_k(1-t_k)\le\tfrac{3}{4}\Delta^2.
	\]
	Let $d_{\mathcal{C}}$ denote the exact distance to the sampled set $\mathcal{C}$. This distance function is 1-Lipschitz, and trilinear interpolation gives $\operatorname{interp}(G,\mathbf{p})=\sum_i w_i\,d_{\mathcal{C}}(\mathbf{v}_i)$. Therefore,
	\begin{align*} \big|\operatorname{interp}(G,\mathbf{p})-d_{\mathcal{C}}(\mathbf{p})\big| 	&=\Big|\sum_i w_i\big(d_{\mathcal{C}}(\mathbf{v}_i)-d_{\mathcal{C}}(\mathbf{p})\big)\Big| \\ &\le\sum_i w_i\lVert\mathbf{v}_i-\mathbf{p}\rVert \le\Big(\sum_i w_i\lVert\mathbf{v}_i-\mathbf{p}\rVert^2\Big)^{1/2}. \end{align*}
	The first inequality follows from the Lipschitz property of $d_{\mathcal{C}}$, and the second follows from Jensen's inequality. The interpolation error is therefore at most $(\sqrt{3}/2)\Delta$, or \SI{1.73}{mm} when $\Delta=\SI{2}{mm}$. This bound applies only to interpolation of distances to the sampled set. It does not by itself ensure accurate registration.

	\section{Fixed Checkpoint, Varying Optimizer Seed}\label{sec:supp_fixed}
	\begin{table}[H]
		\centering
		\footnotesize
		\setlength{\tabcolsep}{3pt}
		\renewcommand{\arraystretch}{1.3}
		\caption{Fixed-checkpoint results: SR (\%) over 20 runs per case, using the benchmark checkpoint and 3 optimizer seeds. Table~\ref{tab:supp_ub100k} gives the details for UltraBones100k. Pelvis registrations succeeded in S1 and S5 (100\% SR in both), whereas none succeeded in S2--S4. The resulting macro SR was 40.0\%. The variance ratio could not be calculated.}\label{tab:fixed_ckpt}
		\begin{minipage}[t]{0.49\textwidth}
			\renewcommand{\arraystretch}{1.3}
			\centering
			\begin{tabular}[t]{l ccc c}
				\toprule
				& \multicolumn{3}{c}{Optimizer seed} & \\
				Case & 1 & 2 & 3 & Range \\
				\midrule
				\multicolumn{5}{l}{\textit{Failure-prone SpineDepth}}\\
				S3 L3 cam0 & 20 & 25 & 5 & 20 \\
				S3 L5 cam1 & 40 & 55 & 45 & 15 \\
				S4 L4 cam0 & 65 & 60 & 55 & 10 \\
				S5 L4 cam0 & 0 & 0 & 0 & 0 \\
				S6 L4 cam0 & 65 & 80 & 70 & 15 \\
				S7 L1 cam1 & 85 & 75 & 75 & 10 \\
				S7 L4 cam1 & 75 & 75 & 85 & 10 \\
				S8 L1 cam0 & 85 & 90 & 85 & 5 \\
				S8 L1 cam1 & 55 & 65 & 85 & 30 \\
				S8 L2 cam1 & 75 & 60 & 55 & 20 \\
				Macro SR (\%) & 56.5 & 58.5 & 56.0 & -- \\
				Variance ratio & \multicolumn{3}{c}{0.77} & \\
				\bottomrule
			\end{tabular}
		\end{minipage}\hfill
		\begin{minipage}[t]{0.49\textwidth}
			\renewcommand{\arraystretch}{1.3}
			\centering
			\begin{tabular}[t]{l ccc c}
				\toprule
				& \multicolumn{3}{c}{Optimizer seed} & \\
				Case & 1 & 2 & 3 & Range \\
				\midrule
				\multicolumn{5}{l}{\textit{Random SpineDepth (10 cases)}}\\
				Macro SR (\%) & 97.0 & 98.5 & 97.5 & -- \\
				Variance ratio & \multicolumn{3}{c}{0.76} & \\
				\midrule
				\multicolumn{5}{l}{\textit{UltraBones100k (8 cases)}}\\
				Macro SR (\%) & 76.9 & 78.8 & 77.5 & -- \\
				Variance ratio & \multicolumn{3}{c}{0.35} & \\
				\bottomrule
			\end{tabular}
		\end{minipage}
	\end{table}

	\section{Crossed Design: Per-UDF Results}\label{sec:supp_crossed}
	Each macro SR in the following table was computed over 10 perturbations per case.
	
	\begin{table}[H]
		\centering\scriptsize
		\setlength{\tabcolsep}{3pt}
		\renewcommand{\arraystretch}{1.3}
		\caption{Macro SR (\%) for each UDF training seed (row) and optimizer seed (column); R is the range across optimizer seeds.}
		\resizebox{\textwidth}{!}{%
			\begin{tabular}{l cccccc c@{\hspace{9pt}} cccccc c@{\hspace{9pt}} cccccc c}
				\toprule
				& \multicolumn{7}{c}{SpineDepth (70 cases)} & \multicolumn{7}{c}{UltraBonesHip (15 cases)} & \multicolumn{7}{c}{UltraBones100k (28 cases)} \\
				\cmidrule(lr){2-8}\cmidrule(lr){9-15}\cmidrule(lr){16-22}
				UDF & 1 & 2 & 3 & 4 & 5 & 6 & R & 1 & 2 & 3 & 4 & 5 & 6 & R & 1 & 2 & 3 & 4 & 5 & 6 & R \\
				\midrule
				1 & 91.0 & 91.1 & 89.0 & 91.6 & 90.6 & 90.3 & 2.6 & 80.7 & 80.0 & 77.3 & 78.7 & 84.7 & 79.3 & 7.3 & 91.4 & 91.4 & 93.2 & 92.5 & 93.2 & 92.1 & 1.8 \\
				2 & 87.9 & 86.3 & 87.9 & 87.9 & 89.9 & 87.7 & 3.6 & 80.0 & 81.3 & 79.3 & 75.3 & 78.0 & 78.7 & 6.0 & 86.1 & 88.2 & 85.4 & 90.0 & 86.8 & 88.2 & 4.6 \\
				3 & 89.1 & 88.3 & 86.6 & 87.4 & 88.4 & 88.1 & 2.6 & 70.7 & 71.3 & 69.3 & 75.3 & 73.3 & 74.7 & 6.0 & 88.2 & 90.4 & 90.0 & 88.9 & 91.1 & 89.6 & 2.9 \\
				4 & 92.1 & 92.1 & 92.4 & 92.1 & 92.0 & 92.1 & 0.4 & 80.7 & 80.0 & 78.7 & 84.7 & 80.7 & 82.0 & 6.0 & 90.0 & 89.6 & 90.0 & 89.3 & 88.6 & 91.1 & 2.5 \\
				5 & 90.3 & 92.0 & 90.4 & 91.4 & 90.9 & 91.6 & 1.7 & 84.0 & 84.0 & 83.3 & 82.0 & 84.0 & 84.0 & 2.0 & 86.1 & 86.4 & 83.2 & 86.1 & 84.3 & 87.5 & 4.3 \\
				6 & 82.7 & 82.3 & 82.3 & 83.1 & 82.9 & 82.1 & 1.0 & 76.7 & 80.0 & 75.3 & 77.3 & 80.0 & 76.7 & 4.7 & 83.6 & 84.6 & 83.2 & 87.9 & 85.7 & 86.8 & 4.7 \\
				\bottomrule
		\end{tabular}}
	\end{table}

	\section{Continuous Errors on UltraBones100k}\label{sec:supp_cont}
	Table~\ref{tab:cont} lists the registration errors on all 28 UltraBones100k cases for the 6 seeds of each method. The median errors were similar for the 2 methods.
	
	\begin{table}[H]
		\centering
		\footnotesize
		\setlength{\tabcolsep}{3pt}
		\renewcommand{\arraystretch}{1.3}
		\caption{Continuous registration errors for all 28 UltraBones100k cases (3,360 runs per method across 6 seeds). Errors are RTE (mm) and RRE (degrees); Median and P90 (90th percentile) are computed over all runs. SR$_{2\times}$ uses limits of \SI{8}{mm} and $10^\circ$. Failures $<2\times$ fall within these relaxed limits; Translation only denotes failures with RTE $\geq$ \SI{4}{mm} and RRE $<5^\circ$.}\label{tab:cont}
		\begin{tabular}{llcccccccc}
			\toprule
			& & SR & SR$_{2\times}$ & \multicolumn{2}{c}{RTE} & \multicolumn{2}{c}{RRE} & Failures & Translation \\
			\cmidrule(lr){5-6}\cmidrule(lr){7-8}
			Method & Bones & (\%) & (\%) & Median & P90 & Median & P90 & $<2\times$ (\%) & only (\%) \\
			\midrule
			UDF & all    & 88.1 & 100.0 & 1.76 & 4.11 & 1.51 & 3.61 & 100.0 & 95.0 \\
			& fibula & 82.1 & 100.0 & 2.26 & 4.96 & 1.48 & 3.59 & 100.0 & 94.4 \\
			& tibia  & 94.2 & 100.0 & 1.31 & 3.74 & 1.55 & 3.63 & 100.0 & 96.9 \\
			PDG & all    & 86.5 & 99.3  & 1.75 & 4.31 & 1.63 & 3.71 & 95.1  & 98.0 \\
			& fibula & 83.0 & 98.7  & 2.12 & 5.72 & 1.64 & 3.79 & 92.3  & 98.3 \\
			& tibia  & 90.1 & 100.0 & 1.40 & 3.97 & 1.62 & 3.52 & 100.0 & 97.6 \\
			\bottomrule
		\end{tabular}
	\end{table}

	\section{Supplementary Tables}\label{sec:supp_tables}
	The following tables give additional detail: PDG results for other voxel sizes, including times and speedups (Table~\ref{tab:voxel_sr}; SR only in Table~\ref{tab:voxel_main}), scores for returned and ground-truth poses in failed UltraBones100k runs (Table~\ref{tab:rescore}), and grid size and memory use (Table~\ref{tab:memgrid}).
	
	\begin{table}[H]
		\centering
		\small
		\setlength{\tabcolsep}{4pt}
		\sisetup{detect-weight=true,detect-family=true,mode=text}
		\caption{Baseline and PDG results at \SIlist{1;2;3}{mm} voxel sizes. UltraBonesHip and UltraBones100k use the same runs as Table~\ref{tab:main}. For SpineDepth, the Baseline and \SI{2}{mm} PDG results are from Table~\ref{tab:main}; the \SI{1}{mm} and \SI{3}{mm} PDG results are from an earlier run. $\Delta$SR is the paired difference from the Baseline (\si{\pp}); speedup is relative to the Baseline in this table. Build times are in Table~\ref{tab:cost}.}\label{tab:voxel_sr}
		\begin{tabular}{ll S[table-format=2.1] S[table-format=+2.2,retain-explicit-plus] S[table-format=3.2] S[table-format=2.2]}
			\toprule
			Dataset & Method & {SR (\%)} & {$\Delta$SR (\si{\pp})} & {Time (s)} & {Speedup ($\times$)} \\
			\midrule
			SpineDepth     & Baseline          & 88.8 & {--} & 48.76  & 1.00 \\
			& PDG, \SI{1}{mm}   & 97.7 & +8.93  &  3.96  & 12.31 \\
			& PDG, \SI{2}{mm}   & 97.1 & +8.36  &  3.95  & 12.35 \\
			& PDG, \SI{3}{mm}   & 97.0 & +8.21  &  3.87  & 12.60 \\
			\midrule
			UltraBonesHip  & Baseline          & 73.7 & {--} & 105.08 & 1.00 \\
			& PDG, \SI{1}{mm}   & 92.0 & +18.33 &  6.02  & 17.45 \\
			& PDG, \SI{2}{mm}   & 92.7 & +19.00 &  4.95  & 21.22 \\
			& PDG, \SI{3}{mm}   & 91.0 & +17.33 &  4.96  & 21.20 \\
			\midrule
			UltraBones100k & Baseline          & 90.2 & {--} & 51.03  & 1.00 \\
			& PDG, \SI{1}{mm}   & 89.6 & -0.54  & 10.88  & 4.69 \\
			& PDG, \SI{2}{mm}   & 86.3 & -3.93  & 10.25  & 4.98 \\
			& PDG, \SI{3}{mm}   & 78.4 & -11.78 & 10.18  & 5.01 \\
			\bottomrule
		\end{tabular}
	\end{table}
	
	\begin{table}[H]
		\centering
		\caption{Objective scores for returned and ground-truth poses in 46 failed \SI{2}{mm} PDG runs (16 S6 fibula, 14 S13 fibula, 16 S13 tibia). Returned lower counts runs where the returned pose has a lower objective; Advantage is the median percentage reduction. Mesh uses preoperative mesh triangles; Exact uses the nearest sampled-cloud point.}\label{tab:rescore}
		\begin{tabular}{lcccc}
			\toprule
			& Returned lower & \multicolumn{3}{c}{Median advantage (\%)} \\
			\cmidrule(lr){3-5}
			Distance field & (of 46) & S6 fibula & S13 fibula & S13 tibia \\
			\midrule
			Mesh (triangles) & 46 & 26.5 & 15.2 & 47.6 \\
			Exact (sampled cloud) & 46 & 15.3 & 8.8 & 28.7 \\
			Trained UDF & 46 & 28.0 & 12.9 & 47.0 \\
			PDG, \SI{1}{mm} & 46 & 8.7 & 6.1 & 23.0 \\
			PDG, \SI{2}{mm} & 46 & 6.7 & 3.3 & 15.2 \\
			PDG, \SI{3}{mm} & 46 & 5.3 & 2.1 & 11.6 \\
			\bottomrule
		\end{tabular}
	\end{table}
	
	\begin{table}[H]
		\centering
		\small
		\setlength{\tabcolsep}{4pt}
		\caption{Grid geometry and memory by dataset. $\ell$ is the mean bounding-box diagonal; Aspect is the longest-to-shortest edge ratio (mean, maximum); Fill is the fraction of $[-a,a]^3$ covered by the bounding box. Near is the cube volume within \SI{4}{mm} or \SI{10}{mm} of the surface (Monte Carlo, $10^6$ points per case). Grid memory is mean float32 storage ($4N^3$ bytes). The final column shows the largest \SI{1}{mm} grid.}\label{tab:memgrid}
		\begin{tabular}{l c c cc cc ccc c}
			\toprule
			& & & & & \multicolumn{2}{c}{Near (\%)} & \multicolumn{4}{c}{Grid memory (\si{\MB})} \\
			\cmidrule(lr){6-7}\cmidrule(lr){8-11}
			Dataset & Cases & $\ell$ (\si{mm}) & Aspect & Fill (\%) & $\le\!4$ & $\le\!10$ & \SI{1}{mm} & \SI{2}{mm} & \SI{3}{mm} & max.\ \SI{1}{mm} \\
			\midrule
			SpineDepth     & 70 & 98  & 1.4 (1.9)  & 36.3 & 8.2 & 19.8 & 6.6 & 0.9  & 0.3  & 9   \\
			UltraBonesHip  & 15 & 243 & 2.3 (3.2)  & 16.3 & 1.7 & 4.2  & 103 & 13.1 & 3.9  & 214 \\
			UltraBones100k & 28 & 375 & 7.1 (12.3) & 2.8  & 0.3 & 0.7  & 359 & 45.3 & 13.6 & 500 \\
			\bottomrule
		\end{tabular}
	\end{table}

	\section{Rescoring Failed UltraBones100k Registrations}\label{sec:supp_rescore}
	\begin{figure}[H]
		\vspace{12pt}
		\centering
		\includegraphics[width=0.9\textwidth,height=0.78\textheight,keepaspectratio]{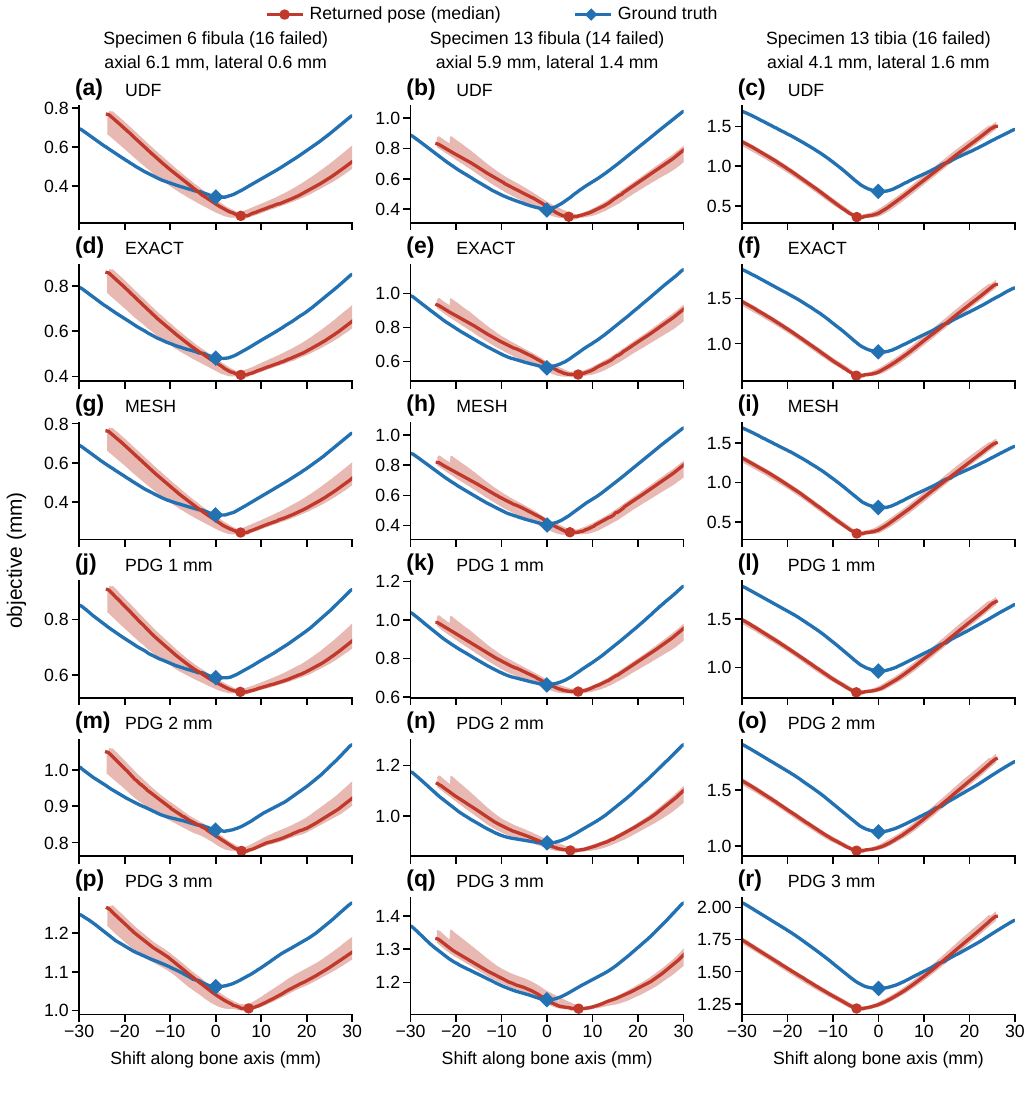}
		\caption{Axial objective scans of 46 failed reruns from S6 fibula, S13 fibula, and S13 tibia. The objective used during registration was recalculated at the same poses. Panels (a)--(c) show the trained UDF; (d)--(f) the sampled cloud (EXACT); (g)--(i) the mesh (MESH); (j)--(l) the \SI{1}{mm} PDG; (m)--(o) the \SI{2}{mm} PDG; and (p)--(r) the \SI{3}{mm} PDG. The shaded regions show the variation between runs, with the median drawn as a bold red line. Blue marks the ground-truth pose, and the markers indicate the minima. Table~\ref{tab:rescore} reports relative scores to account for differences in objective scale.}
		\label{fig:rescore}
	\end{figure}
	In 45 of the 46 failures from the rerun, the returned pose was still within the doubled limits (RTE below \SI{8}{mm} and RRE below $10^\circ$). The largest errors were \SI{8.8}{mm} and $4.9^\circ$.
	
\end{document}